\documentclass[runningheads]{llncs}
\usepackage[T1]{fontenc}
\usepackage{newtxtext}
\usepackage{amsmath}
\usepackage[varvw]{newtxmath}
\usepackage{booktabs}
\usepackage{tikz}
\usepackage{pgfplots}
\pgfplotsset{compat=1.16}
\usetikzlibrary{positioning,arrows.meta,fit,shapes.geometric}
\usepackage[colorlinks=true,linkcolor=blue,citecolor=blue,urlcolor=blue,breaklinks=true]{hyperref}
\begin{document}

\title{New Product Forecasting in CPG \& Retail}
\titlerunning{New Product Forecasting in CPG \& Retail}

\author{Ankur Verma\inst{1} \and
Ankit Raj\inst{2}}
\authorrunning{A. Verma et al.}
\institute{TrueGradient AI\\
${}^{1}$\email{ankur@truegradient.ai}, ${}^{2}$\email{ankit@truegradient.ai}}

\maketitle

\begin{abstract}
New products have no past, yet planners must commit stock before their first season. Our system routes every item by lifestage and gives it a credible history. Items with no sales borrow a frequency-aware 90-day history from lifestage cohorts (first 60 days, first 90 days, existing) matched on a relaxing dimension hierarchy and bounded by three robust guards. Items with less than a season of sales receive a synthetic year from ranked analogues, scored on hierarchy, price, cost band, level, shape and stability, and built as the item's own level $\times$ hierarchy-pooled seasonality $\times$ damped analogue trend. A cross-learning AutoML stack with neural learners, trained on real and synthetic history, emits distribution-free probabilistic forecasts; a temporal reinforcement-learning agent selects among them and a statistical (offset) forecast month by month under an analogue-informed seasonal guard. On a masked CPG and retail portfolio scored on realised demand, lifestage cohorts reconstruct launch-window sales with $0.17$ WMAPE against $0.61$ for cohorts of established items; analogue-seeded cross-learning cuts launch WMAPE by $9.6\%$ against the statistical forecast and $10.0\%$ against cold-start machine learning; and the agent cuts launch bias from $+18.5\%$ to $+1.6\%$, raising the realised planning reward by $6.9\%$ at a measured accuracy cost.

\end{abstract}

\section{Introduction}
\label{sec:intro}

In consumer packaged goods (CPG) and retail, a growing share of revenue comes from items that did not exist a year ago: a new colour or size of a running line, a seasonal capsule, a line extension into another channel. In the portfolio studied here, items launched within the last year make up close to a third of all planned series. They are planned with the least information and carry the most risk.

\paragraph{Why standard forecasting fails on launches.}
A forecasting stack that serves established items well breaks on a launch in three ways. With no seasonal evidence, it falls back to the recent level and flattens the season. Early-life sales mix the launch ramp, promotions and an incomplete season, so the level is mis-estimated. Intervals and downstream corrections rely on residuals the item has not yet produced. Planners respond by forecasting from a similar item, a widespread but rarely systematic practice~\cite{ref_kahn,ref_goodwin}.

\paragraph{Our approach.}
We make the planner's analogy explicit, auditable and automatic, and connect it to the rest of the forecasting system (Fig.~\ref{fig:arch}). Every item is routed by its \emph{lifestage}. An item with no sales borrows a short history from \emph{lifestage cohorts}, items in their first 60 or 90 days or established items, matched on a dimension hierarchy that relaxes until a cohort is found. An item with a few months of sales goes to an \emph{analogue engine}, which ranks like-for-like items with at least one full season and synthesises the missing year. The backfilled history enters a \emph{cross-learning AutoML} stack, trained globally across established and new items, which outputs a distribution-free ladder of probabilistic forecasts. A \emph{temporal RL agent} chooses among these values and a statistical (offset) forecast at each future month, under a structural guard built from the same analogue-informed seasonal profile.

\paragraph{Contributions.}
(1)~Lifestage routing, with cohort generation for zero-history items (Sect.~\ref{sec:cohort}) and an analogue scoring and synthesis method (Sects.~\ref{sec:score}--\ref{sec:synth}). (2)~A cross-learning AutoML stack and distribution-free action set in which synthetic and real history are learnt jointly (Sect.~\ref{sec:automl}). (3)~A temporal agent with context-matched replay and a launch policy that pools evidence across new items (Sect.~\ref{sec:rl}), illustrated by a worked episode (Sect.~\ref{sec:episode}). (4)~An evaluation on realised demand over genuine and simulated launches, including the cases where the agent does not improve accuracy (Sect.~\ref{sec:exp}).

\section{Related Work}
\label{sec:related}

New-product forecasting follows two classical routes. Diffusion models describe adoption over a product's life~\cite{ref_bass}, and life-cycle curves can be clustered and assigned to launches from their attributes~\cite{ref_hu}. Forecasting by analogy matches a launch to similar past products and adjusts their trajectory~\cite{ref_goodwin}; surveys of practice show it is the dominant method in industry, usually applied by hand~\cite{ref_kahn}. Global models share structure across series and help short ones~\cite{ref_montero}, and pooled gradient-boosted trees remain hard to beat~\cite{ref_m5}. Our earlier work framed forecast refinement as reward-based selection under a Forecast Value Add (FVA) objective~\cite{ref_gilliland}, on top of a stacked ensemble~\cite{ref_nlp,ref_wolpert} and using the vocabulary of contextual bandits and reinforcement learning~\cite{ref_bandit,ref_sutton}. Here we extend that work to items with no history of their own.

\section{Problem Formulation}
\label{sec:problem}

Let $i$ index an item--channel series and $t$ a period with seasonal cycle $m$ (here $m=12$, monthly). A series with no sales at the activity end date is a \emph{zero-history} item. A \emph{recipient} is an active series that has lived fewer than $m$ periods since its first sale $\mathit{fs}_i$; an \emph{analogue} (donor) is an active series with at least $m$ periods of life. For a recipient we seek a backfilled history $\tilde y_{i,b}$ for $b\in\mathcal W_i=\{\mathit{fs}_i-m,\dots,\mathit{fs}_i-1\}$, then a forecast $f_{i,t}$ over the horizon. Accuracy and bias over an evaluation set $\mathcal E$ are
\begin{equation}
\mathrm{WMAPE}(\mathcal E)=\frac{\sum_{(i,t)\in\mathcal E}|f_{i,t}-a_{i,t}|}{\sum_{(i,t)\in\mathcal E}a_{i,t}},\qquad \mathrm{Bias}(\mathcal E)=\frac{\sum_{(i,t)\in\mathcal E}(f_{i,t}-a_{i,t})}{\sum_{(i,t)\in\mathcal E}a_{i,t}},
\label{eq:wmape}
\end{equation}
with $a_{i,t}$ realised demand. For a downstream step $A$ and an upstream step $B$, the Forecast Value Add is $\mathrm{FVA}(A\,\|\,B)=100\,(\mathrm{WMAPE}_B-\mathrm{WMAPE}_A)/\mathrm{WMAPE}_B$, positive when $A$ improves on $B$.

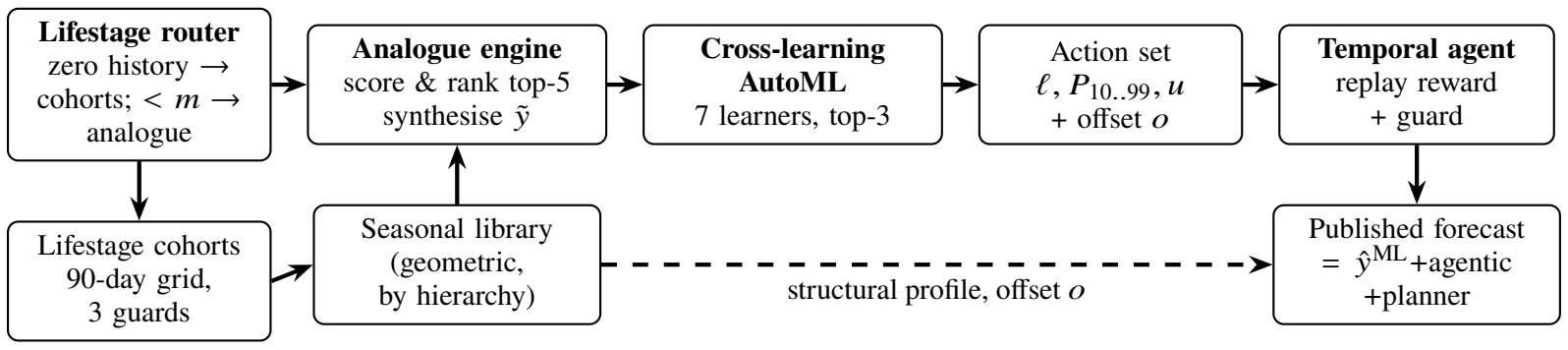
\begin{figure}[tb]
\centering
\begin{tikzpicture}[scale=0.8,transform shape,font=\scriptsize,node distance=3mm,
 box/.style={draw,rounded corners=2pt,align=center,inner sep=3pt,minimum height=10mm},
 arr/.style={-{Stealth[length=1.6mm]},thick}]
\node[box,text width=20mm] (H) {\textbf{Lifestage router}\\zero history $\rightarrow$\\cohorts; $<m$ $\rightarrow$\\analogue};
\node[box,text width=23mm,right=of H] (A) {\textbf{Analogue engine}\\score \& rank top-5\\synthesise $\tilde y$};
\node[box,text width=23mm,right=of A] (M) {\textbf{Cross-learning}\\\textbf{AutoML}\\7 learners, top-3};
\node[box,text width=20mm,right=of M] (L) {Action set\\$\ell,P_{10..99},u$\\+ offset $o$};
\node[box,text width=21mm,right=of L] (R) {\textbf{Temporal agent}\\replay reward\\+ guard};
\node[box,text width=22mm,below=5mm of A] (S) {Seasonal library\\(geometric, by hierarchy)};
\node[box,text width=20mm,below=5mm of H] (C) {Lifestage cohorts\\90-day grid,\\3 guards};
\draw[arr] (H)--(C); \draw[arr] (C.east)--(S.west);
\node[box,text width=22mm,below=5mm of R] (P) {Published forecast\\$=\hat y^{\mathrm{ML}}+$agentic\\$+$planner};
\draw[arr] (H)--(A); \draw[arr] (A)--(M); \draw[arr] (M)--(L); \draw[arr] (L)--(R); \draw[arr] (R)--(P);
\draw[arr] (S)--(A); \draw[arr,dashed] (S.east) -- node[below]{structural profile, offset $o$} (P.west);
\end{tikzpicture}
\caption{Pipeline. The router sends zero-history items to lifestage cohorts (Sect.~\ref{sec:cohort}) and short series to the analogue engine (Sects.~\ref{sec:score}--\ref{sec:synth}); the AutoML stack learns from real and synthetic history together (Sect.~\ref{sec:automl}); the agent selects a published value per month (Sect.~\ref{sec:rl}).}
\label{fig:arch}
\end{figure}

\section{Lifestage Routing and History Creation}
\label{sec:analogue}

\subsection{Zero-History Items: Lifestage Cohorts}
\label{sec:cohort}

\paragraph{A frequency-aware grid.} An item that has never sold has nothing to rescale, so it borrows a short history from items at a comparable point in their life. The history covers the most recent 90 days in the run's own cadence: $n=\max\bigl(1,\mathrm{round}(P\cdot90/365.25)\bigr)$ periods, with $P=365.25$, $52.18$, $12$ or $4$ periods per year, that is 90 daily, 13 weekly, 3 monthly or one quarterly period. The grid is taken from the real timestamps of the history, so every imputed point coincides with an existing period and no stray point falls on a volatile boundary period.

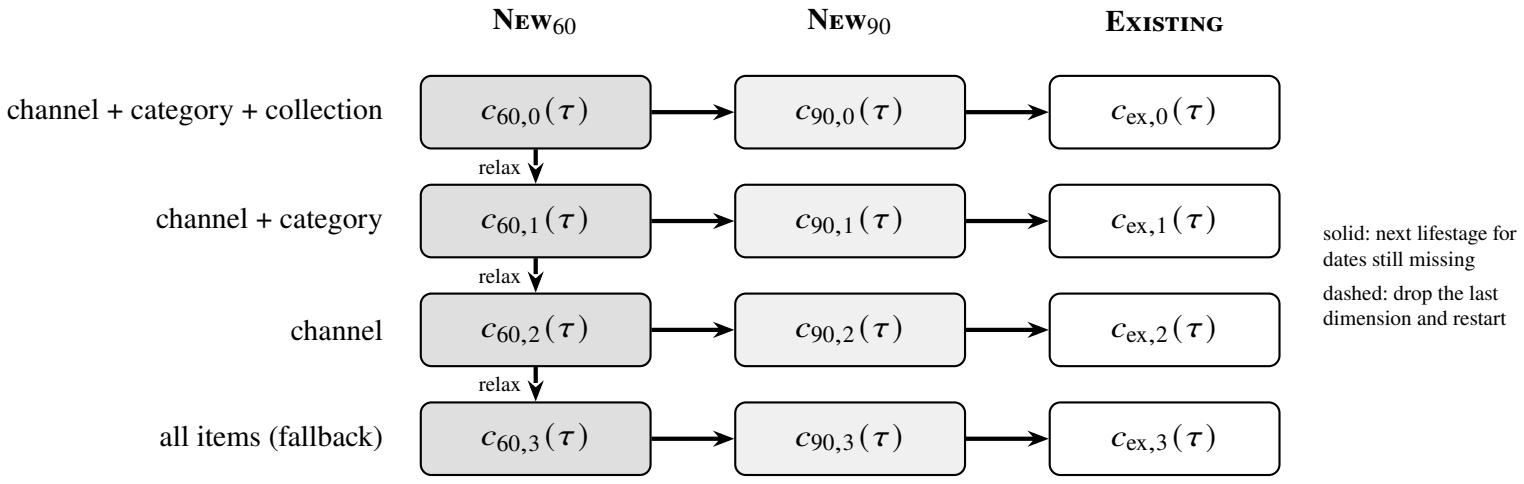
\begin{figure}[tb]
\centering
\begin{tikzpicture}[scale=0.8,transform shape,font=\scriptsize,
 cell/.style={draw,rounded corners=2pt,minimum width=19mm,minimum height=6mm,align=center},
 arr/.style={-{Stealth[length=1.4mm]},thick},rel/.style={-{Stealth[length=1.4mm]},thick,dashed}]
\node[font=\scriptsize\bfseries] at (2.6,0.45) {$\textsc{New}_{60}$};
\node[font=\scriptsize\bfseries] at (5.2,0.45) {$\textsc{New}_{90}$};
\node[font=\scriptsize\bfseries] at (7.8,0.45) {$\textsc{Existing}$};
\foreach \lv/\j/\y in {{channel + category + collection}/0/-0.3,{channel + category}/1/-1.2,{channel}/2/-2.1,{all items (fallback)}/3/-3.0}{
  \node[anchor=east] at (1.45,\y) {\lv};
  \node[cell,fill=gray!25] (a\j) at (2.6,\y) {$c_{60,\j}(\tau)$};
  \node[cell,fill=gray!12] (b\j) at (5.2,\y) {$c_{90,\j}(\tau)$};
  \node[cell] (e\j) at (7.8,\y) {$c_{\mathrm{ex},\j}(\tau)$};
  \draw[arr] (a\j)--(b\j); \draw[arr] (b\j)--(e\j);}
\foreach \j/\k in {0/1,1/2,2/3} \draw[rel] (a\j)--node[left,font=\tiny]{relax} (a\k);
\node[align=left,anchor=west,font=\tiny] at (9.0,-1.65) {solid: next lifestage for\\dates still missing\\[2pt]dashed: drop the last\\dimension and restart};
\end{tikzpicture}
\caption{Lifestage cohort lattice for a zero-history item. Rows relax the dimension hierarchy; columns order the lifestages. Each cell is a cohort value $c_{\ell,j}(\tau)$ of Eq.~\eqref{eq:cohort}; the first cell that yields values fills the missing grid dates.}
\label{fig:lattice}
\end{figure}

\paragraph{Lifestages and the dimension ladder.} Every historical row carries a lifestage $\ell\in\{\textsc{New}_{60},\textsc{New}_{90},\textsc{Existing}\}$: an item in its first 60 days, in days 61--90, or established. For dimensions $D=(d_1,\dots,d_K)$, here channel, category and collection, the cohort value at date $\tau$ is the median target of all rows in lifestage $\ell$ that match the first $K-j$ dimensions,
\begin{equation}
c_{\ell,j}(\tau)=\mathrm{med}\bigl\{y_{k,\tau}:\ \ell_{k,\tau}=\ell,\ x_{k,d_1..d_{K-j}}=x_{i,d_1..d_{K-j}}\bigr\},
\label{eq:cohort}
\end{equation}
with drivers averaged rather than taking the median. Generation walks the lattice of Fig.~\ref{fig:lattice}. At the most granular level ($j=0$) it fills the grid from $\textsc{New}_{60}$, then $\textsc{New}_{90}$, then $\textsc{Existing}$, filling each date at most once. If no lifestage yields a value, it drops the last dimension and repeats, ending with an all-item fallback.

\paragraph{Three guards.} Cohort values are protected three times. First, the median in Eq.~\eqref{eq:cohort} ignores freak rows. Second, a cohort band clips each value to $[\min y,\ \max(1.2\,Q_{90}(y),1.2\,\mathrm{med}(y))]$ over the item's matched cohort; a 90th-percentile ceiling, unlike a maximum, cannot be set by a single outlier. Third, an internal-consistency cap holds every period below $1.5\times$ the median of the item's own generated series, removing the boundary-period spike that a change in cohort composition can create. Generated rows are flagged \texttt{generated}, missing columns take a type-consistent default ($0$ or \texttt{UNKNOWN}), and series that leave the assortment survive as zero-valued \texttt{Deprecated} placeholders. Once the item records sales, it leaves the cohort route and becomes an analogue recipient (Sect.~\ref{sec:score}), starting in the \emph{very short} tier of Sect.~\ref{sec:synth}.

\subsection{Scoring Analogues}
\label{sec:score}

For recipient $r$, the candidates are analogues that launched before the fill window opens and that match the hard-match columns (here the channel). Six similarities in $[0,1]$ are computed on the recipient's live window $\mathcal L_r$:
\begin{equation}
\begin{aligned}
s^{\mathrm{dim}}&=\frac{\sum_k\omega_k\,\mathbb 1[x_{r,k}=x_{d,k}]}{\sum_k\omega_k},\qquad
s^{\mathrm{price}}=e^{-|\ln(p_r/p_d)|/\tau_p},\qquad
s^{\mathrm{level}}=e^{-|\ln\rho_{rd}|/\tau_\ell},\\
s^{\mathrm{shape}}&=\tfrac12\bigl(1+\mathrm{corr}_{\mathcal L_r}(y_r,y_d)\bigr),\qquad
s^{\mathrm{stab}}=e^{-|\ln(\bar y_d^{\mathcal L_r}/\bar y_d^{\mathcal W_r})|},\qquad
s^{\mathrm{id}}=\tfrac12\bigl(\mathrm{pre}+\mathrm{seq}\bigr).
\end{aligned}
\label{eq:sims}
\end{equation}
In Eq.~\eqref{eq:sims} the dimensions $x_{\cdot,k}$ are the product hierarchy (category, collection, size) and a cost band, $p$ is the median selling price, $\rho_{rd}=(\bar y_d+0.5)/(\bar y_r+0.5)$ is the level ratio on $\mathcal L_r$, and $s^{\mathrm{id}}$ blends the common-prefix share and sequence similarity of the item codes with the context match. The score is the weighted mean over the components that are defined,
\begin{equation}
\mathrm{score}_{rd}=\frac{\sum_c w_c\,s^c_{rd}}{\sum_{c:\,s^c_{rd}\text{ defined}}w_c},\qquad w=(0.25,0.10,0.15,0.20,0.20,0.10)
\label{eq:score}
\end{equation}
for (dim, id, price, level, shape, stability), with $\tau_p=0.25$ and $\tau_\ell=0.6$. A candidate is eligible only if it sold in at least half of the fill window, $\rho_{rd}\in[0.25,4]$, its level shift lies in $[1/4,4]$ (a phase-out guard), it sold in at least half of the recipient's selling periods, and $s^{\mathrm{dim}}\ge0.25$. The five best candidates with a score of at least $0.35$ under Eq.~\eqref{eq:score} are kept, so a planner can switch ranks or choose none.

\subsection{History as Level $\times$ Seasonality $\times$ Trend}
\label{sec:synth}

Copying an analogue and rescaling it transfers the analogue's promotional spikes and ignores the recipient's own level. We instead synthesise
\begin{equation}
\tilde y_{r,b}=\Lambda_r\;\mathcal S_r\bigl[\pi(b)\bigr]\;g_r^{-(\mathit{fs}_r-b)/m}\;\Bigl(\mathrm{clip}\Bigl(\frac{y_{d,b}+\epsilon}{\bar y_d\,\mathcal S_d[\pi(b)]+\epsilon},\tfrac12,2\Bigr)\Bigr)^{\theta},
\label{eq:synth}
\end{equation}
where $\pi(b)$ is the season position of $b$. The five ingredients of Eq.~\eqref{eq:synth} are described below.

\paragraph{Seasonal library.} Every long series contributes a ratio-to-level profile. Profiles are pooled by median at each hierarchy level (global, channel, category, collection) and blended from coarse to fine in \emph{log space}, with shrinkage $w=n/(n+k)$ and $k=5$:
\begin{equation}
\begin{aligned}
\mathcal S^{(l)}&=\exp\bigl(w_l\ln\mathcal S^{\mathrm{grp}}_l+(1-w_l)\ln\mathcal S^{(l-1)}\bigr),\\
\mathcal S_r&=\bigl(\exp(\beta\ln\mathcal S^{\mathrm{pool}}_r+(1-\beta)\ln\mathcal S_d)\bigr)^{\eta},
\end{aligned}
\label{eq:geo}
\end{equation}
normalised to mean one. A linear blend would fill troughs ($0.5\cdot0.02+0.5\cdot1=0.51$); the geometric blend of Eq.~\eqref{eq:geo} keeps them ($\sqrt{0.02}=0.14$). The index is never clipped; positions without support are interpolated circularly, and thin evidence only shrinks the amplitude through $\eta\le1$.

\paragraph{Level, trend, texture.} The level uses only the recipient, as an index-weighted ratio of sums over its usable (post-ramp) periods $\mathcal U_r$, $\Lambda_r=\sum_{\mathcal U_r}y_{r,t}/\sum_{\mathcal U_r}\mathcal S_r[\pi(t)]$, so a few low-index months cannot inflate it. The trend $g_r=\mathrm{clip}(\exp(0.5\,\mathrm{med}_d\ln g_d),0.6,1.6)$ is the damped median year-on-year growth of the top analogues, applied backwards. The texture exponent $\theta$ lets the analogue's residual move the curve by a bounded amount without transferring its spikes.

\paragraph{Dormancy, anchor, cap, bridge.} Positions whose index is below $10\%$ of the peak are off-season; there the value may only fall, towards the analogue's smoothed and rescaled sales, so a dead off-season stays dead. Where the recipient has already lived the same season, the value is blended with its own de-trended observation, with weight $\alpha^{\mathrm{anc}}$. A season-aware cap, $\mathrm{cap}_b=\kappa^{\mathrm{pk}}\,Q_{95}(y_r)\,\mathrm{clip}(\mathcal S_r[\pi(b)]/\max_{\mathcal U_r}\mathcal S_r,1,\lambda^{\max})$, is enforced by scaling the \emph{whole} window by $\min(1,\min_b \mathrm{cap}_b/\tilde y_b)$, which preserves shape instead of creating plateaus. Finally, the last periods are blended into the mean of the first real rows, so no cliff separates synthetic and real history. New rows copy price, cost and master data from the recipient's own earliest row, never from the analogue.

\paragraph{Evidence tiers.} The recipient's usable periods as a share of $m$ select a tier, \emph{very short} ($\le0.1$), \emph{short} ($\le0.3$), \emph{medium} ($\le0.6$) or \emph{long}, which sets the parameters $(\eta,\lambda^{\max},\kappa^{\mathrm{pk}},\alpha^{\mathrm{anc}},\beta,\theta)$ of Eqs.~\eqref{eq:synth}--\eqref{eq:geo} from $(0.8,1.7,1.5,0.2,0.85,0.1)$ to $(1.0,3.0,2.0,0.6,0.45,0.25)$. The less a recipient has lived, the more the synthesis leans on the pool and the more conservative its amplitude and cap.

\section{Cross-Learning AutoML and the Probabilistic Action Set}
\label{sec:automl}

\paragraph{Global design.} One model is trained across all series, established and backfilled. A training example is a triple (series $i$, origin $o$, target $t=o+h$ with $h\in\{1,\dots,6\}$), and the target is scale-free, $z=\ln(1+y_{i,t}/s_{i,o})$, with $s_{i,o}$ the mean of the last twelve periods plus one half. The features are the horizon, Fourier and ordinal calendar terms, event-month flags, the recent level relative to $s$, the seasonal lags $y_{t-11},y_{t-12},y_{t-13}$, the prior-year ratio of the target month to the origin month, history length, encoded hierarchy, log price, log cost and margin. For a recipient, the seasonal lags and the prior-year ratio are read from the synthetic year of Eq.~\eqref{eq:synth}. This is how the analogue informs the model, and how new items add examples for established ones.

\paragraph{Learner pool and stacking.} Seven learners span four families: histogram-based and classical gradient-boosted trees, a linear model, a random forest and extremely randomised trees, and two neural networks (multi-layer perceptrons of $64$--$32$ and $128$--$64$--$32$ units). Learners are ranked on validation WMAPE alone, and the best $k=3$ are refitted and averaged with equal weights~\cite{ref_wolpert,ref_m5}.

\paragraph{Distribution-free ladder.} From the stack's validation residuals relative to the forecast, $e_{i}=(a-\hat y)/(\hat y+1)$, a robust dispersion $\sigma_i=1.4826\,\mathrm{MAD}(e_i)$ is shrunk to the portfolio value with $n_0=6$, so a launch with few residuals inherits the portfolio's uncertainty. Cantelli's inequality, $\Pr(Y-\mu\ge\kappa\sigma)\le(1+\kappa^2)^{-1}$, gives $\kappa=2$ at a one-sided tolerance of $0.2$ for any distribution with finite variance. The half-width is bounded to keep the menu local, and the rungs are placed piecewise around the base, so that $P_{50}=\hat y$:
\begin{equation}
\begin{aligned}
\delta_{i,t}&=\hat y_{i,t}\,\mathrm{clip}(\kappa\sigma_i,0.3,0.6),\qquad \ell=\max(0,\hat y-\delta),\quad u=\hat y+\delta,\\
P_q&=\begin{cases}\ell+\frac{q}{0.5}(\hat y-\ell), & q\le0.5,\\ \hat y+\frac{q-0.5}{0.5}(u-\hat y), & q>0.5,\end{cases}\qquad q\in\{0.1,\dots,0.9,0.99\}.
\end{aligned}
\label{eq:ladder}
\end{equation}

\paragraph{The offset (statistical) forecast.} The thirteenth action is a classical statistical forecast: the recent level, de-seasonalised over the last three periods, times the seasonal index of the series' last twelve (real or synthetic) periods. Together with the rungs of Eq.~\eqref{eq:ladder} it forms the action set $\mathcal A$:
\begin{equation}
o_{i,t}=\frac{\sum_{\tau=o-2}^{o}y_{i,\tau}}{\sum_{\tau=o-2}^{o}\mathcal I_i[\pi(\tau)]}\;\mathcal I_i[\pi(t)],\qquad \mathcal A=\{\ell,P_{10},\dots,P_{90},P_{99},u,o\}.
\label{eq:offset}
\end{equation}
The offset forecast is also the statistical reference in our evaluation (Sect.~\ref{sec:exp}).

\section{Temporal Reinforcement Learning Agent}
\label{sec:rl}

\paragraph{Decision process.} A decision is taken for each segment $g$ at each horizon position $t$. Formally this is an offline contextual bandit evaluated by the direct method~\cite{ref_sutton,ref_bandit}; the state holds the action values of Eq.~\eqref{eq:offset}, the calendar position, the seasonal index, event flags and the outcomes of comparable past decisions.

\paragraph{Context-matched replay.} For horizon $h=t-o$, the references are the rolling backtests of the same stack at the same horizon over the last six periods, $\tau\in\{o-5,\dots,o\}$. Each records the value every action would have published and the realised demand. For a recipient, references that fall in its backfill window are scored against the synthetic year, so the agent learns from the analogue's periods as well as from the item's short real record. Each reference is weighted by recency and context similarity,
\begin{equation}
\omega_\tau\propto\rho^{\,o-\tau}\exp\Bigl(-\tfrac1{\tau_c}\bigl\|c_{i,t}-c_{i,\tau}\bigr\|^2\Bigr),\qquad c=(\mathcal I_i[\pi(\cdot)],\ \mathbb 1[\text{event month}]),
\label{eq:weight}
\end{equation}
with $\rho=0.8$ and $\tau_c=0.5$.

\paragraph{Per-step reward.} Let $v_a$ be the value of action $a$, and $\tilde a$ the demand after an inter-quantile fence ($Q_{0.2}-1.5\,\mathrm{IQR}$, $Q_{0.8}+1.5\,\mathrm{IQR}$) on the series' own history. With $\bar\omega_\tau$ the normalised weights of Eq.~\eqref{eq:weight}, the reward combines accuracy, bias and de-spiked accuracy:
\begin{equation}
R_{g,t}(a)=\sum_\tau\bar\omega_\tau\Bigl[w_1\Bigl(1-\tfrac{\sum_i|v_a-a_{i,\tau}|}{\sum_i a_{i,\tau}}\Bigr)+w_2\Bigl(1-\tfrac{|\sum_i(v_a-a_{i,\tau})|}{\sum_i a_{i,\tau}}\Bigr)+w_3\Bigl(1-\tfrac{\sum_i|v_a-\tilde a_{i,\tau}|}{\sum_i\tilde a_{i,\tau}}\Bigr)\Bigr],
\label{eq:reward}
\end{equation}
with $(w_1,w_2,w_3)=(0.34,0.33,0.33)$ and winner $a^\star_{g,t}=\arg\max_aR_{g,t}(a)$.

\paragraph{Launch policy.} Per-step winners over-fit when evidence is thin. Established series are segmented by channel and category, while all recipients form one pooled \emph{launch segment}. A winner other than $P_{50}$ is accepted only if it beats $P_{50}$ under Eq.~\eqref{eq:reward} in at least two-thirds of the weighted references (a consistency gate); otherwise the agent stays central. Recipients with fewer than four real periods keep the base forecast.

\paragraph{Structural guard and resolution.} The winning value is checked against the seasonal index $\mathcal I_i$ of the (backfilled) history and the calendar-matched prior-year anchor $A_{i,t}=y_{i,t-m}\,\hat g_i$, where $\hat g_i=\mathrm{clip}\bigl((\textstyle\sum_{o-2}^{o}y+1)/(\sum_{o-14}^{o-12}y+1)\bigr)^{1/2}$ is bounded to $[0.6,1.6]$. A peak ($\mathcal I\ge1.35$) is floored at $0.95A$, a trough ($\mathcal I\le0.70$) is capped at $1.10A$, and every row is capped at $1.25\times$ the largest real actual for launches ($2\times$ otherwise). If the guard moved the target, it is resolved to the nearest sanctioned value, $a(i,t)=\arg\min_{a\in\mathcal A}|y^{\mathrm{tgt}}_{i,t}-v_a(i,t)|$, so every published figure is one the pipeline produced. The published value decomposes as $\hat y^{\mathrm{ML}}+(\hat y^{\mathrm{RL}}-\hat y^{\mathrm{ML}})+(\mathrm{pred}-\hat y^{\mathrm{RL}})$: the model, agentic and planner layers.

\section{Worked Episode: One Launch, One Month}
\label{sec:episode}

We follow one genuine launch through the pipeline of Fig.~\ref{fig:arch}, with masked identities. Item~R sells on the marketplace channel in category C1. Its first sale fell in December 2025, so at the forecast origin (end of April 2026) it has five real months, $24,29,20,13,8$: an evidence share of $5/12$ and the \emph{medium} tier of Sect.~\ref{sec:synth}.

\paragraph{Analogue.} Five candidates pass the gates of Sect.~\ref{sec:score}. The top-ranked analogue is in category C2 of the same channel and cost band, priced $4\%$ higher ($s^{\mathrm{price}}=0.84$). Only one of four dimensions matches ($s^{\mathrm{dim}}=0.25$), yet it ranks first under Eq.~\eqref{eq:score} (score $0.56$) on level, shape and stability. Eq.~\eqref{eq:synth} synthesises December 2024--November 2025 as $38,29,21,19,12,18,6,12,12,18,23,20$: Item~R's own level, a pooled seasonality with a summer trough, and a damped analogue trend $g=0.81$.

\paragraph{Forecast and actions.} For June 2026 ($h=2$), the stack forecasts $\hat y=10.0$. With $\sigma=0.36$, the half-width in Eq.~\eqref{eq:ladder} hits its $0.6\hat y$ bound, so the ladder runs from $\ell=4.0$ through $P_{40}=8.8$ to $u=16.0$. The offset forecast of Eq.~\eqref{eq:offset} is $o=6.0$, reading the synthetic June trough.

\paragraph{Reward and guard.} In the pooled launch segment, the reward of Eq.~\eqref{eq:reward} ranks $P_{40}$ and $o$ jointly first ($R=0.491$), ahead of $P_{30}$ ($0.473$) and $P_{50}$ ($0.450$), and $P_{40}$ passes the consistency gate. June is a structural trough of the backfilled profile ($\mathcal I=0.35$), so the guard caps the value at $1.10A=1.10\times6\times0.89=5.9$ and resolves it to the nearest sanctioned value, $o=6.0$. Realised demand was $7$: the model's error of $3.0$ units falls to $1.0$. In layers, $6.0=10.0-4.0+0$: the model, an agentic layer of $-4.0$ that restores the trough the analogue revealed, and no planner override.

\section{Experiments}
\label{sec:exp}

\subsection{Data, Masking and Protocol}
\label{sec:protocol}

The data are the monthly sales of a CPG brand selling through its own web store, a marketplace and wholesale retail, with the item master (category, collection, size, colour), selling price and unit cost. Products, categories and channels are masked, and all outcomes are reported as ratios. The history runs from November 2024 to October 2026. The forecast origin is the end of April 2026, and the six months from May to October 2026 are scored against realised demand with Eq.~\eqref{eq:wmape}. Zero-history items are tested separately (Sect.~\ref{sec:expcohort}). For forecasting we evaluate three populations. \emph{Genuine launches} ($8.7\%$ of series) first sold between June 2025 and February 2026 and are active through the test window. \emph{Simulated launches} ($15.0\%$) are mature items whose history before January 2026 is hidden, in five folds, so that the synthetic year can be compared with the truth. \emph{Established} items ($20.1\%$) provide context. The methods are \emph{Stat.}, the offset forecast of Eq.~\eqref{eq:offset}; \emph{ML cold}, the AutoML stack without backfill; \emph{ML copy}, with the top analogue copied and rescaled; \emph{ML analogue}, with the synthesis of Eq.~\eqref{eq:synth}; and the agent on top of ML analogue, per segment (\emph{RL}) or with the launch policy (\emph{RL launch}). \emph{Reward} is the realised value of Eq.~\eqref{eq:reward} on the test window, the objective the agent optimises.

\subsection{Zero-History Items: Do Lifestage Cohorts Represent a Launch?}
\label{sec:expcohort}

\begin{table}[tb]
\caption{Launch-window reconstruction for items first sold in August 2026 (monthly run, 3-period grid, item's own sales hidden), using the cohort generator of Sect.~\ref{sec:cohort}. Med.\ ratio is the median of generated over realised three-month volume per item.}\label{tab:cohort}
\centering\scriptsize\setlength{\tabcolsep}{4pt}
\begin{tabular}{lcccccc}
\toprule
Cohort generator & Aug & Sep & Oct & WMAPE & Bias & Med.\ ratio\\
\midrule
Lifestage lattice + 3 guards (Fig.~\ref{fig:lattice}) & \textbf{0.19} & \textbf{0.25} & 0.11 & 0.173 & \textbf{+0.036} & \textbf{1.00}\\
\quad without the guards & 0.20 & 0.25 & 0.12 & 0.183 & +0.049 & \textbf{1.00}\\
\quad without relaxation & \textbf{0.19} & \textbf{0.25} & \textbf{0.10} & \textbf{0.171} & +0.038 & \textbf{1.00}\\
\quad without dimensions (lifestage only) & 0.31 & 0.28 & 0.21 & 0.260 & $-0.167$ & \textbf{1.00}\\
\textsc{Existing} cohorts only & 0.58 & 0.80 & 0.53 & 0.614 & $-0.078$ & 0.76\\
\bottomrule
\end{tabular}
\end{table}

We test the cohort route on the $17.3\%$ of series first sold in August 2026. For each item we hide its own sales, generate its August--October 2026 window (three periods on the monthly grid) from the remaining items with Eq.~\eqref{eq:cohort}, and compare the result with what it sold. Table~\ref{tab:cohort} shows that the lifestage is what matters. Cohorts of established items miss the launch curve badly ($0.614$ WMAPE, with a typical item generated at three-quarters of its volume), whereas $\textsc{New}_{60}$ and $\textsc{New}_{90}$ cohorts of the same channel, category and collection reproduce it ($0.173$), with a median volume ratio of exactly one. Dropping the dimensions keeps the right volume for a typical item but misses the large ones (bias $-16.7\%$). The guards trim $5\%$ of the error, and relaxation rarely triggers, because almost every item finds a sibling cohort at the finest level.

These cohorts are \emph{contemporaneous}: siblings launched in the same wave sell in the same months, so Table~\ref{tab:cohort} measures how well a cohort represents an item that joins a live collection, not a pre-launch forecast. Aligning by age instead and using only earlier launch waves, the all-item cohort reaches $0.561$ WMAPE (bias $-37.6\%$), and matching dimensions makes it worse, because earlier waves of the same collections sold far more.

\subsection{How Faithful Is the Synthetic Year?}
\label{sec:expfid}

\begin{table}[tb]
\caption{Synthetic history (Eq.~\eqref{eq:synth}) against the hidden true history of simulated launches. Peak ratio is synthetic over true volume in November--December.}\label{tab:fid}
\centering\scriptsize\setlength{\tabcolsep}{5pt}
\begin{tabular}{lccc}
\toprule
Backfill & WMAPE vs.\ truth & median shape corr. & peak ratio\\
\midrule
Flat recipient level & 0.643 & -- & 0.28\\
Copy \& rescale top analogue & 0.587 & \textbf{0.679} & \textbf{1.01}\\
Level $\times$ seasonality $\times$ trend, Eq.~\eqref{eq:synth} & \textbf{0.537} & 0.654 & 0.67\\
\bottomrule
\end{tabular}
\end{table}

An analogue passed all gates of Sect.~\ref{sec:score} for $98.6\%$ of simulated launches, with a median of five ranked options and a median score of $0.80$; the dormancy gate was active for $52\%$ of them and the shape-preserving cap bound for $12\%$. Table~\ref{tab:fid} shows that the synthesis is the most accurate reconstruction of the hidden year: $8.5\%$ closer than copying and $16.5\%$ closer than a flat level. Copying keeps the month-to-month shape slightly better and the holiday peak in total, but carries the analogue's level and spikes into every month; the synthesis understates the peak by a third. In aggregate, both backfills track the true profile from January to November; the gap is December ($1.72$ against a true $3.28$ index), where the launch bridge blends the last synthetic month into the first real, post-holiday rows.

\subsection{Genuine Launches}
\label{sec:explaunch}

\begin{table}[tb]
\caption{Genuine launches: WMAPE (Eq.~\eqref{eq:wmape}) by month of 2026 and over the window, bias and realised reward (Eq.~\eqref{eq:reward}). Best in bold.}\label{tab:main}
\centering\scriptsize\setlength{\tabcolsep}{3.4pt}
\begin{tabular}{lcccccccccc}
\toprule
Method & May & Jun & Jul & Aug & Sep & Oct & Window & Bias & Reward\\
\midrule
Stat.\ (offset) & 0.74 & 0.84 & 0.99 & 0.98 & 0.89 & 1.47 & 0.936 & +0.034 & 0.351\\
ML cold & \textbf{0.47} & 0.77 & 1.04 & 1.10 & 0.99 & 1.87 & 0.940 & +0.369 & 0.238\\
ML copy & \textbf{0.47} & 0.78 & 0.95 & 0.92 & 0.91 & 1.68 & 0.866 & +0.335 & 0.298\\
ML analogue & 0.52 & \textbf{0.73} & \textbf{0.89} & \textbf{0.91} & 0.90 & 1.59 & \textbf{0.846} & +0.185 & 0.363\\
\midrule
RL & 0.73 & 0.79 & 0.95 & 0.96 & 0.95 & 1.44 & 0.921 & +0.041 & 0.359\\
RL launch & 0.67 & 0.78 & 1.00 & 0.99 & \textbf{0.84} & \textbf{1.39} & 0.891 & \textbf{+0.016} & \textbf{0.388}\\
\bottomrule
\end{tabular}
\end{table}

\paragraph{The analogue carries the accuracy.} Table~\ref{tab:main} gives the headline. Seeding the cross-learning stack with the synthetic year lowers the window WMAPE of genuine launches from $0.940$ (cold start) to $0.846$, an FVA of $10.0\%$, and beats the statistical forecast by $9.6\%$ and analogue copying by $2.3\%$. It also halves the cold-start bias, from $+36.9\%$ to $+18.5\%$: without a seasonal year, the model extrapolates the launch level into the summer trough. Cold-start ML is best only in May, the month closest to its last observation.

\paragraph{The agent buys bias with accuracy.} The agent moves the published forecast towards the structural profile. With the launch policy it cuts bias from $+18.5\%$ to $+1.6\%$, the best of all methods, and wins September and October, the two months in which every forecast over-shot. It raises the realised reward by $6.9\%$ over ML analogue ($0.388$ against $0.363$) but gives up $5.3\%$ of WMAPE (FVA $-5.3\%$; $+4.8\%$ against the statistical forecast and $+5.2\%$ against cold start), mostly in May, where its pull towards the seasonal profile overrides a level the stack had right. For a planner who orders against the forecast, a near-unbiased plan with a slightly wider monthly error is often the better commitment; where month-level accuracy is the objective, the stack alone should be published.

\paragraph{What the agent chose.} On genuine launches the launch policy published the offset forecast on $43\%$ of rows, the central rung $P_{50}$ on $30\%$ and $P_{40}$ on $12\%$; extreme rungs together took under $5\%$, and $4\%$ of rows were gated by history. The guard of Sect.~\ref{sec:rl} moved and re-resolved $30\%$ of rows, almost all in summer troughs of the backfilled profile.

\subsection{Ablations, Simulated Launches and Established Items}
\label{sec:expabl}

\begin{table}[tb]
\caption{Left: agent ablations on genuine launches. Right: other populations of Sect.~\ref{sec:protocol} (window WMAPE / bias / reward).}\label{tab:abl}
\centering\scriptsize\setlength{\tabcolsep}{3pt}
\begin{tabular}{lccc}
\toprule
Agent variant & WMAPE & Bias & Reward\\
\midrule
RL (per segment) & 0.921 & +0.041 & 0.359\\
\quad no structural guard & 0.938 & +0.098 & 0.328\\
\quad no offset action & 0.915 & +0.068 & 0.356\\
\quad accuracy-only reward & 0.941 & +0.050 & 0.340\\
\quad replay off ($P_{50}$ + guard) & \textbf{0.882} & +0.036 & \textbf{0.388}\\
RL launch (pooled + consistency) & 0.891 & \textbf{+0.016} & \textbf{0.388}\\
\bottomrule
\end{tabular}\hfill
\begin{tabular}{lcc}
\toprule
Method & Simulated & Established\\
\midrule
Stat. & .649/+.15/.515 & .770/+.24/.406\\
ML cold & \textbf{.456}/$-$.07/\textbf{.672} & .796/+.59/.272\\
ML copy & .695/+.44/.390 & .775/+.56/.297\\
ML analogue & .579/+.24/.532 & \textbf{.726}/+.50/.350\\
RL & .624/+.11/.546 & .738/\textbf{+.24}/\textbf{.427}\\
RL launch & .663/+.19/.492 & --\\
ML true hist. & .777/+.59/-- & --\\
\bottomrule
\end{tabular}
\end{table}

\paragraph{The guard is the useful part of the agent on launches.} Removing the structural guard worsens every metric (Table~\ref{tab:abl}, left), and an accuracy-only reward ($w_2=w_3=0$ in Eq.~\eqref{eq:reward}) is worse than the three-part reward. Switching replay off and keeping only the guard matches the launch policy on reward and beats it on WMAPE: over six recent backtest periods, mostly from a different season, per-step replay has too little comparable evidence for items this young. Pooling recipients and requiring consistency recovers the reward and gives the lowest bias, which is why the launch policy is the one we deploy, with the guard-only variant as the natural fallback. Both were compared on the scored window, so the choice should be confirmed on later months.

\paragraph{Simulated launches reveal a life-cycle effect.} On mature items with hidden history, cold-start ML wins (Table~\ref{tab:abl}, right). The synthesis is not the reason: the same model given the items' \emph{true} history does far worse ($0.777$) than with the synthetic year ($0.579$). These ageing items sold far less in summer 2026 than in summer 2025, so any forecast anchored to last year over-shoots. Simulated launches therefore test reconstruction (Table~\ref{tab:fid}), not the forecasting of genuine launches.

\paragraph{Cross-learning helps established items.} With backfilled launches in training, the WMAPE of established items falls from $0.796$ to $0.726$ ($8.8\%$ FVA), and there the agent halves bias and raises the realised reward by $22\%$ at a $1.7\%$ accuracy cost.

\subsection{The Live Horizon of the New Range}
\label{sec:explive}

The live forecast for the new range ($31.5\%$ of series) cannot yet be scored. Every new series carries an analogue-backed prior year, and $57.6\%$ are still inside the four-month gate of Sect.~\ref{sec:rl} and publish the stack unchanged. For the rest, the statistical forecast compresses the holiday peak to $1.29\times$ the mean month, against $1.94\times$ in the analogue-backed reference; the stack recovers the amplitude ($1.94\times$), and the agent's profile correlates at $0.998$ with the reference, against $0.975$ for the stack and $0.912$ for the statistical forecast. The agent moves $31\%$ of the stack's volume and lowers the twelve-month total to $87\%$ of the stack, near the reference ($93\%$); planners then move a further $28\%$.

\subsection{Limitations}
\label{sec:limits}

One brand, one origin and six scored months give depth, not generality; every method over-forecast October 2026, and differences of a few points are within the noise of one season. The pipeline is a compact reproduction of the deployed engines, the neural learners did not enter the top three on this data, and the launch-policy choices were compared on the scored window. The synthesis understates holiday peaks, which the guard can only partly restore, and the cohort test of Sect.~\ref{sec:expcohort} uses contemporaneous siblings.

\section{Conclusion}
\label{sec:conclusion}

New products can be forecast with the same machinery as established ones once they are given a credible past, and the right past depends on the item's lifestage. Items with no sales are best represented by cohorts of launches in their first 60 or 90 days, not by established items (Table~\ref{tab:cohort}). For items with a few months of sales, the analogue engine builds that past from the launch's own level, seasonality pooled geometrically across the hierarchy and a damped analogue trend, reconstructing hidden history more faithfully than copying (Table~\ref{tab:fid}). Learnt jointly in a cross-learning AutoML stack, the synthetic year lowered launch WMAPE by $10\%$ against cold-start machine learning and by $9.6\%$ against the statistical forecast (Table~\ref{tab:main}). A temporal agent on top removed almost all launch bias and raised the realised planning reward at a cost in month-level accuracy; its replay needs pooled, consistent evidence for items this young (Table~\ref{tab:abl}). Future work includes calendar-matched replay and scoring the live new range as its first season completes.

\begin{credits}
\subsubsection{\ackname} The authors would like to thank Siddharth Shahi and Vishnu Bhanderi for their contribution towards architecture improvements; Ankit Solanki and Vasu Bhanderi for front development; Namrata Gupta and Sharad LM for helpful discussions and insights over the methodology and implementation.
\end{credits}

\end{document}